\documentclass[10pt,letterpaper]{article}

\usepackage[T1]{fontenc}
\usepackage[utf8]{inputenc}
\usepackage{lmodern}
\usepackage{microtype}
\usepackage[margin=1.0in]{geometry}
\usepackage{booktabs}
\usepackage{tabularx}
\usepackage{array}
\usepackage{xcolor}
\usepackage{tikz}
\usetikzlibrary{arrows.meta,positioning,calc,decorations.pathreplacing}
\usepackage{enumitem}
\usepackage{fancyvrb}
\usepackage{caption}
\usepackage{titlesec}
\usepackage[colorlinks=true,linkcolor=blue!55!black,citecolor=blue!55!black,urlcolor=blue!55!black]{hyperref}

\definecolor{frameblue}{RGB}{26,86,180}
\definecolor{framebg}{RGB}{235,243,255}
\definecolor{threadamber}{RGB}{180,105,14}
\definecolor{threadbg}{RGB}{254,246,232}
\definecolor{tailgray}{RGB}{95,99,104}
\definecolor{tailbg}{RGB}{241,243,244}
\definecolor{readgreen}{RGB}{24,128,56}
\definecolor{writecrimson}{RGB}{197,34,31}
\definecolor{codebg}{RGB}{248,249,250}
\definecolor{codeframe}{RGB}{218,220,224}

\newcolumntype{L}[1]{>{\raggedright\arraybackslash}p{#1}}
\newcolumntype{R}[1]{>{\raggedleft\arraybackslash}p{#1}}
\newcolumntype{Y}{>{\raggedright\arraybackslash}X}

\setlist[itemize]{topsep=2pt,itemsep=1.5pt,leftmargin=1.5em}
\setlist[enumerate]{topsep=2pt,itemsep=1.5pt,leftmargin=1.6em}

\titleformat{\section}{\large\bfseries}{\thesection.}{0.5em}{}
\titleformat{\subsection}{\normalsize\bfseries}{\thesubsection}{0.5em}{}
\titlespacing*{\section}{0pt}{10pt}{3pt}
\titlespacing*{\subsection}{0pt}{7pt}{2.5pt}

\title{\textbf{\Large Frames: The Prompt Cache as a Third Category of Agent Context,\\[3pt] Beside Memory and Skills}}
\author{
  \textbf{Bing Dai}\thanks{\texttt{bingdai@google.com}} \qquad
  \textbf{Junlin Liu}\thanks{\texttt{junlinl@google.com}}\\[4pt]
  Google
}
\date{December 2026}

\begin{document}
\maketitle

\begin{abstract}
\noindent
Language agents manage two categories of context: \textbf{Memory} holds what the agent knows (Park et al., 2023; Packer et al., 2023), and \textbf{Skills} hold how it works (Wang et al., 2023; Anthropic, 2025). Both decide \emph{what} enters the prompt, but neither governs what the prompt \emph{costs}. For long-running agents, input cost is dominated by the provider's prompt cache. Across 206,753 model calls and 14,022 sessions recorded in a single developer's production workspace on an agent harness for coding and productivity work between July and November 2026, 89.9\% of prompt tokens were served from cache. Cache writes were only 9.3\% of prompt tokens, yet they accounted for 54--68\% of input spend. A hit-rate dashboard reports such an agent as healthy while most of its input budget goes to rewrites.

\medskip\noindent
We propose \textbf{Frames} as a third category of agent context. A Frame is a named, versioned, byte-stable prompt prefix paired with a sharing and lifetime policy, a per-call cost and reset ledger, and a replay evaluation that prices policy changes on recorded traffic before deployment. Like a skill, a Frame is a declarative file (\texttt{FRAME.md}) owned and versioned by the user.

\medskip\noindent
We make five contributions:
\begin{enumerate}[topsep=2pt,itemsep=1pt,leftmargin=1.4em]
  \item \textbf{The Frame abstraction (\S 3):} A formal definition of Frames, the \texttt{FRAME.md} file format, and why Frames cannot be reduced to working memory.
  \item \textbf{Production measurement study (\S 4):} An analysis of 206,753 calls with every cache reset labelled by cause. The largest expense is not idle expiry (15\% of write spend) but warm prefixes the agent failed to read (59\%).
  \item \textbf{System interventions and negative results (\S 5):} Five harness changes that cut weekly cache-write spend by 23\% in replay, alongside two intuitive policies that lose money: keep-alive pings (costing 6.5$\times$ the rewrites they spared) and a 1-hour cache lifetime on interactive threads (+31\% weekly write spend).
  \item \textbf{Observability and evaluation surfaces (\S 6):} A shipped cache Bill and per-thread X-ray that surface avoidable rewrites rather than hit rate, paired with a replay gate.
  \item \textbf{Empirical evaluation and scope taxonomy (\S 7--\S 8):} An end-to-end implementation of \texttt{FRAME.md} evaluated across three live experiments (34 threads): a project Frame raises first-call cache reads from 16.3\% to 72.9\% ($-61\%$ first-call cost); \texttt{lifetime:\ auto} breaks even on the third thread when arrivals are 7--15 minutes apart ($-27\%$ first-call cost vs.\ \texttt{5m}); and pinning 3 repository files eliminates opening file-read turns ($-40\%$ whole-turn cost, $-29\%$ wall time)---followed by a data-driven design for six Frame scopes beyond projects.
\end{enumerate}
\end{abstract}

\section{Introduction}

An agent's context window is the sole interface between its accumulated state and what the model sees on the next call. Prior work has organized that state into two categories, each established by naming a structure, building it into an agent, and measuring its effect by ablation:

\begin{itemize}
  \item \textbf{Memory.} Generative Agents (Park et al., 2023) introduced the \emph{memory stream}, a natural-language log retrieved by recency, importance, and relevance, synthesized into higher-level reflections. MemGPT (Packer et al., 2023) framed context management as an operating-system problem: the context window is RAM, external storage is disk, and the agent pages state between them.
  \item \textbf{Skills.} Voyager (Wang et al., 2023) introduced an indexed library of executable skills. Anthropic's Agent Skills (2025) standardized skills as \texttt{SKILL.md} directories loaded via \emph{progressive disclosure}: roughly 100 tokens of metadata per skill sit in the prompt, while the full instructions load only on demand. CoALA (Sumers et al., 2023) unified both categories into working memory plus episodic, semantic, and procedural long-term memory.
\end{itemize}

These categories govern \emph{what} the model sees. They ignore a property that now governs agent economics: providers price cached prefixes very differently from fresh tokens. On Anthropic's API, writing to the 5-minute cache costs $1.25\times$ the base input rate, writing to the 1-hour cache costs $2.0\times$, and reading from cache costs $0.05$--$0.10\times$ (Anthropic, 2025b). Because prompt caches match strictly from the first byte, a single mutated byte early in the prompt converts every subsequent token from a read into a write. Two agents sending semantically identical context can differ several-fold in cost depending on prefix stability.

In the production agent harness we study, long-running threads carry prefixes of roughly 250k tokens assembled from 17 system blocks, an 85-tool declaration, and conversation history. Although 89.9\% of prompt tokens are read from cache, the 9.3\% written to cache represent 54\% of input spend when reads are billed at $0.10\times$ base and 68\% at $0.05\times$ (\S 4.1). The operational question is not how often the cache hits, but which rewrites the agent caused and could have avoided.

Neither Memory nor Skills owns this problem. A memory digest that re-renders hourly is valid memory management that invalidates every block behind it. A skill loader that appends tools mid-thread is valid capability management that forces a full rewrite. Existing APIs expose low-level mechanisms (breakpoints, TTLs, session-affinity hints) and observability tools report token counters, but no agent abstraction lets users inspect why a cache broke, declare the prefix a group of calls shares, or price a cache policy on recorded traffic before shipping it.

We argue that the prompt cache is a third category of agent context, with its own user-owned object, lifecycle, and evaluation: a \textbf{Frame}.

\begin{quote}
\itshape
Skills are how the agent works. Memory is what it knows. Frames are what it keeps resident, and what keeping it there costs.
\end{quote}

In MemGPT's operating-system analogy, if the context window is RAM and external storage is disk, the provider's warm KV prefix is the CPU cache, and a Frame is the pinned page frame kept resident across calls.

\section{Background}

\subsection{Provider Prompt Caching}

Major LLM providers cache prompt prefixes under three main models:

\begin{center}
\small
\begin{tabularx}{\textwidth}{l L{3.3cm} L{2.8cm} L{2.5cm} Y}
\toprule
\textbf{Provider} & \textbf{Caching Unit} & \textbf{Caller Controls} & \textbf{Lifetime} & \textbf{Pricing Model} \\
\midrule
Anthropic & Prefix up to a \texttt{cache\_control} breakpoint (max 4 per request) & Breakpoint placement, TTL & 5 min or 1 h, refreshed on read & Write: $1.25\times$ (5m) or $2.0\times$ (1h) base; Read: $0.05$--$0.10\times$ base \\
\addlinespace[3pt]
OpenAI & Automatic prefix matching & \texttt{prompt\_cache\_key} routing hint & Provider-managed & Discounted reads; no explicit write fee \\
\addlinespace[3pt]
Gemini API & Explicit \texttt{CachedContent} resource & Create, update, delete, TTL & Caller-specified & Per-hour storage fee plus discounted reads \\
\bottomrule
\end{tabularx}
\end{center}

Three properties shape agent design:
\begin{enumerate}
  \item \textbf{Strict prefix matching:} Any byte change at offset $k$ invalidates all tokens after $k$.
  \item \textbf{Composite cache keys:} The cache key includes request parameters beyond prompt text, such as reasoning effort (\S 4.3).
  \item \textbf{Locality requirements:} Because distributed serving pools partition KV caches across replicas, a cache hit requires identical tools, identical leading bytes, identical cache-key parameters, and session- or prefix-affinity routing (via a caller-supplied affinity hint or gateway header where supported) to a serving replica holding the entry.
\end{enumerate}

\subsection{Existing Controls and Observability}

In our agent harness, memory uses short-term, long-term, and archived stages with reciprocal-rank fusion (RRF) retrieval over BM25 and vector indices, while skills use \texttt{SKILL.md} progressive disclosure. Both categories provide user-facing objects, lifecycles, and evaluations, yet both mutate the prompt without regard to byte offset or rewrite frequency. Meanwhile, current cache tooling stops short of a context abstraction:

\begin{center}
\small
\begin{tabularx}{\textwidth}{l L{4.2cm} Y l}
\toprule
\textbf{Surface} & \textbf{Visible Metrics} & \textbf{Caller Controls} & \textbf{Pre-deployment Policy Replay} \\
\midrule
Provider APIs & Per-request read/write token counts & Developer-level breakpoints, keys, TTLs & No \\
LLM observability & Cached tokens and cost per trace & None & No \\
Agent applications & Context-window usage meter & None (hardcoded by vendor) & No \\
\bottomrule
\end{tabularx}
\end{center}

\subsection{Baseline Cache Management Without Frames}

Before introducing Frames, the harness managed prompt caching through six point mechanisms, each added after a measured production loss:

\begin{enumerate}
  \item \textbf{System/tail split:} A sentinel divides the system prompt into a static upper half carrying the single system cache breakpoint and a volatile lower tail (current clock, active goal state) rebuilt uncached on every call.
  \item \textbf{Three message breakpoints:} The remaining three breakpoints sit on user messages: the newest message, a lookback bridge when a turn emits more content blocks than the provider's 20-block lookback window, and ordinal fallbacks pinned to every 4th user message. Ordinal pinning replaced tail-relative placement after a trace showed 6 of 12 calls missing the cache.
  \item \textbf{Per-session block freeze:} Blocks rendered from shared state (such as the skills catalogue) are held byte-identical within a session until the session has been idle for 5 minutes or active for 1 hour.
  \item \textbf{Sibling sub-agent affinity routing:} Sub-agents spawned by one parent share a prefix-affinity hint derived from their common prefix, and the first call of a cold batch runs before its siblings. Across 3 batches of 4 concurrent sub-agents, cache hits rose from 15 of 36 calls to 25 of 28.
  \item \textbf{Scheduled-run prefix sharing:} Unattended scheduled jobs share a prefix-affinity hint and use the 1-hour TTL when the prefix recurred within the past hour (\S 5.1).
  \item \textbf{Default 5-minute TTL:} All interactive sessions use the 5-minute TTL without keep-alive pings (\S 5.2).
\end{enumerate}

These six mechanisms are local to a single session or a single parent's sub-agent batch, leaving three structural gaps:

\begin{itemize}
  \item \textbf{No cross-thread sharing for interactive work.} Every new root thread uses its own session ID for replica affinity, and its system breakpoint sits \emph{after} per-thread blocks (user preferences, memory digest, version-control state). Two threads in the same project send identical tools, base instructions, rules, and skills, yet neither can read the other's cache entry.
  \item \textbf{Accidental block ordering.} Prompt block order is determined implicitly by procedural call order in the prompt assembler. Whenever a volatile block sits above a shared block, mutating the volatile block forces a rewrite of everything below it (\S 4.4).
  \item \textbf{Unversioned, untestable layouts.} Because the prompt layout has no identifier or version, cost regressions cannot be attributed to layout edits, and candidate layouts cannot be evaluated before deployment.
\end{itemize}

A Frame closes all three gaps without replacing the six baseline mechanisms, which continue to manage tokens after the frame breakpoint.

\section{The Frame Abstraction}

\subsection{Definition}

A \textbf{Frame} is a 4-tuple $(\mathit{Bytes}, \mathit{Policy}, \mathit{Ledger}, \mathit{Eval})$:

\begin{itemize}
  \item \textbf{Bytes:} An ordered, compiled prefix comprising the tools declaration followed by shared system blocks (base instructions, rules, skills catalogue, pinned documents) up to a dedicated \emph{frame breakpoint}, identified by a content hash.
  \item \textbf{Policy:} The sharing scope (project, job, role, fork, purpose, or team), the cache lifetime (\texttt{5m}, \texttt{1h}, or \texttt{auto}), block freeze rules, and pinned request parameters.
  \item \textbf{Ledger:} Per-call cache-read, cache-write, and uncached token counts, attributed to the Frame version and paired with a classified cause whenever the cache resets.
  \item \textbf{Eval:} A trace replay that prices a candidate Frame policy against recorded call history, paired with a quality evaluation whenever model-visible text or ordering changes.
\end{itemize}

A framed prompt is assembled strictly in order of decreasing stability (Figure~\ref{fig:frame-layout}):

\begin{figure}[htbp]
\centering
\resizebox{\textwidth}{!}{%
\begin{tikzpicture}[font=\sffamily\footnotesize, >=Latex]
  \draw[fill=framebg, draw=frameblue, thick, rounded corners=2pt] (0,0) rectangle (2.3,1.05);
  \node[align=center, text=frameblue!90!black] at (1.15,0.525) {\textbf{Tools}\\{\scriptsize Fixed declaration}};

  \draw[fill=framebg, draw=frameblue, thick, rounded corners=2pt] (2.4,0) rectangle (6.6,1.05);
  \node[align=center, text=frameblue!90!black] at (4.5,0.525) {\textbf{Frame Blocks + Pinned Files}\\{\scriptsize \texttt{layers:} + \texttt{pinned:} (\texttt{FRAME.md})}};

  \draw[fill=threadbg, draw=threadamber, thick, rounded corners=2pt] (6.85,0) rectangle (9.55,1.05);
  \node[align=center, text=threadamber!90!black] at (8.2,0.525) {\textbf{Thread Blocks}\\{\scriptsize Prefs, memory, VCS}};

  \draw[fill=threadbg, draw=threadamber, thick, rounded corners=2pt] (9.65,0) rectangle (12.75,1.05);
  \node[align=center, text=threadamber!90!black] at (11.2,0.525) {\textbf{Conversation History}\\{\scriptsize 3 message breakpoints}};

  \draw[fill=tailbg, draw=tailgray, thick, dashed, rounded corners=2pt] (12.85,0) rectangle (15.4,1.05);
  \node[align=center, text=tailgray!90!black] at (14.125,0.525) {\textbf{Volatile Tail}\\{\scriptsize Clock, delta notes}};

  \draw[very thick, writecrimson, -{Latex[length=2.2mm]}] (6.725,1.45) -- (6.725,0.0);
  \node[above, text=writecrimson, font=\sffamily\scriptsize\bfseries] at (6.725,1.45) {Frame Breakpoint (BP 1)};

  \draw[decorate, decoration={brace, mirror, amplitude=5pt}, thick, frameblue] (0,-0.12) -- (6.6,-0.12)
    node[midway, below=6pt, font=\sffamily\scriptsize\bfseries, text=frameblue] {Shared across scope (steered by hash of \texttt{(tools, frame\_bytes, model)})};

  \draw[decorate, decoration={brace, mirror, amplitude=5pt}, thick, threadamber] (6.85,-0.12) -- (12.75,-0.12)
    node[midway, below=6pt, font=\sffamily\scriptsize\bfseries, text=threadamber] {Per-thread cached state};

  \draw[decorate, decoration={brace, mirror, amplitude=5pt}, thick, tailgray] (12.85,-0.12) -- (15.4,-0.12)
    node[midway, below=6pt, font=\sffamily\scriptsize, text=tailgray] {Uncached};
\end{tikzpicture}%
}
\caption{Prompt assembly in decreasing order of byte stability. The single system cache breakpoint sits at the Frame boundary rather than the end of the system prompt, preserving all 3 message breakpoints for conversation history.}
\label{fig:frame-layout}
\end{figure}
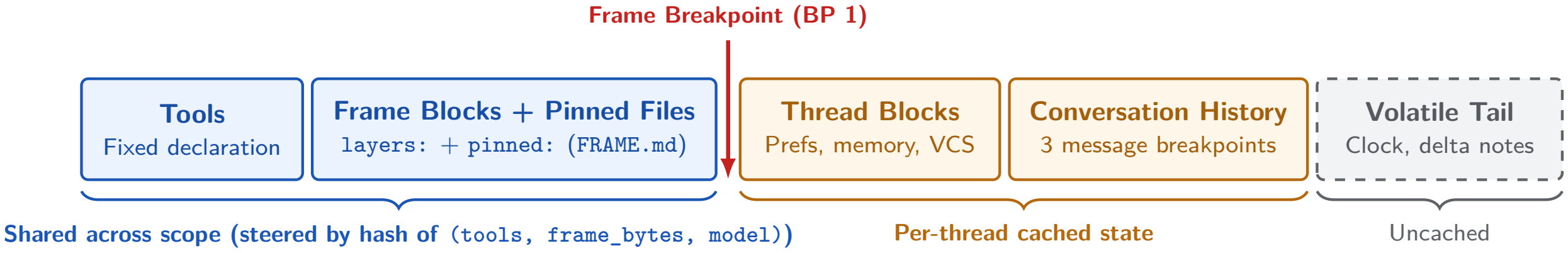

Mid-thread updates to volatile state never mutate the Frame; they are appended to the uncached tail as superseding notes.

\subsection{Declarative Specification: \texttt{FRAME.md}}

Following the \texttt{SKILL.md} pattern, a Frame is a human-readable file stored in the workspace (\texttt{frames/\allowbreak <scope-id>/\allowbreak FRAME.md}). Listing~1 shows the production \texttt{FRAME.md} evaluated in \S 7:

\begin{center}
\begin{minipage}{0.96\textwidth}
\captionsetup{type=figure}
\small\textbf{Listing 1:} Declarative \texttt{FRAME.md} evaluated in \S 7 (\texttt{agent-harness-eng@v1-aacd33e5a458}).
\vspace{2pt}
\begin{Verbatim}[frame=single,framesep=6pt,rulecolor=\color{codeframe},fontsize=\footnotesize]
---
name: agent-harness-eng
version: 1
lifetime: auto          # 5m | 1h | auto (upgrades to 1h when served within the past hour)
layers:                 # shared system blocks, assembled first in this exact order
  - base_instruction
  - user_rules
  - environment
  - python_caps
  - tool_inventory
  - skills_catalog
  - memory_guidance
pinned:                 # project files appended inside the shared prefix
  - path: AGENTS.md
    max_bytes: 8192
  - path: src/turn/AGENTS.md
    max_bytes: 4096
  - path: docs/adr/README.md
    max_bytes: 8192
---
Shared prefix for harness engineering threads. Pinned files capture the repository
conventions nearly every thread reads in its opening turns. Per-thread blocks
(stored preferences, memory digest, VCS state) are excluded so they cannot split
the shared prefix.
\end{Verbatim}
\end{minipage}
\end{center}

The parser enforces scope safety: listing a thread-specific block (such as \texttt{memory\_digest}) in \texttt{layers} is rejected at parse time because it would give each thread a distinct hash. Relative paths in \texttt{pinned} resolve from the Frame's directory (\texttt{frames/<scope-id>/}), while absolute paths resolve directly; the paths in Listing~1 are shortened from absolute repository paths for readability. The Markdown body documents the rationale for human reviewers and is omitted from the prompt.

Compiling \texttt{FRAME.md} performs three actions:
\begin{enumerate}
  \item \textbf{Prefix reordering:} The assembler moves the declared \texttt{layers} to the top of the system prompt, appends \texttt{pinned} files, and inserts a frame marker.
  \item \textbf{Zero-extra-breakpoint placement:} The request builder places the single system cache breakpoint at the frame boundary rather than the end of the system prompt, preserving all 3 message breakpoints for conversation history.
  \item \textbf{Content-addressed affinity routing:} Where the serving layer or gateway supports session- or prefix-affinity hints, framed calls supply an affinity key hashed from \texttt{(tools, frame\_bytes, model)}, while non-textual cache-key parameters (such as reasoning effort and thinking budget) are held constant across the scope by harness policy rather than hashed into the affinity key today. Threads with identical Frame bytes are steered to the same serving replica; a thread whose Frame bytes differ receives a distinct affinity key automatically. Every call logs its Frame identifier (\texttt{<name>@v<version>-\allowbreak <12-hex-hash>}).
\end{enumerate}

\subsection{Why Frames Are Not Working Memory}

A natural question is whether a Frame is simply CoALA's working memory (Sumers et al., 2023) renamed. Three properties separate them:

\begin{enumerate}
  \item \textbf{Byte identity vs.\ semantic equivalence:} Reordering two paragraphs leaves working-memory semantics unchanged but invalidates the Frame and forces a full cache write. Memory optimizes relevance; Frames optimize byte stability.
  \item \textbf{Non-textual cache keys:} Request metadata such as reasoning effort and thinking budgets sit inside the provider's cache key (\S 4.3). No memory taxonomy includes API parameters, yet mutating one invalidates the cache identically to mutating prompt text.
  \item \textbf{Economic decay and break-even:} A Frame decays on a 5- or 60-minute wall-clock timer, carries an upfront write premium ($1.25\times$ or $2.0\times$), and has a quantitative break-even threshold against idle expiry.
\end{enumerate}

\begin{center}
\small
\begin{tabularx}{\textwidth}{L{3.1cm} Y Y Y}
\toprule
\textbf{Dimension} & \textbf{Memory} & \textbf{Skills} & \textbf{Frames} \\
\midrule
Core question & What does the agent know? & How does the agent act? & What stays resident in cache, at what cost? \\
\addlinespace[2pt]
Artifact unit & Fact, episode, or summary & \texttt{SKILL.md} package & \texttt{FRAME.md} and compiled prefix \\
\addlinespace[2pt]
Identity & Semantic meaning & Name and version & Byte hash + cache-key parameters \\
\addlinespace[2pt]
Lifetime & Days to permanent & Until edited & 5--60 minutes, refreshed on read \\
\addlinespace[2pt]
Unmanaged failure mode & Hallucination or stale recall & Missing or wrong capability & Repeatedly rewriting warm prefixes \\
\addlinespace[2pt]
Primary evaluation & Recall and response quality & Task completion rate & Input cost share + response quality \\
\bottomrule
\end{tabularx}
\end{center}

\section{Production Measurement Study}

\subsection{Workload and Methodology}

We analyze 206,753 model calls across 14,022 sessions from a single developer's production workspace between July 26 and November 23, 2026 (containing no other user's data). The workload combines interactive coding threads, spawned sub-agents, and recurring scheduled jobs served through a commercial prefix-caching API. Every call records uncached, cache-read, and cache-write tokens, the byte lengths of all 17 system blocks, the tool list, and (from November 9, 2026; 27,533 calls) an automated reset-cause classification.

\begin{center}
\small
\begin{tabular}{l r}
\toprule
\textbf{Metric} & \textbf{Value} \\
\midrule
Prompt tokens read from cache & 29.35 B (89.9\%) \\
Prompt tokens written to cache & 3.02 B (9.3\%) \\
Prompt tokens uncached & 0.28 B (0.9\%) \\
Cache writes as share of input spend (reads at $0.10\times$ base) & 54.0\% \\
Cache writes as share of input spend (reads at $0.05\times$ base) & 68.4\% \\
\bottomrule
\end{tabular}
\end{center}

To attribute writes across the full history, we built a trace-driven cache simulator that reconstructs each session's timeline under configurable TTLs and provider rate ratios ($1\times$ base input, $0.05$--$0.10\times$ read, $1.25\times$ 5-minute write, $2.0\times$ 1-hour write). Across 182,108 calls in 12,468 sessions, the simulator matches the empirical cache hit rate within 0.1 percentage points (89.5\% vs.\ 89.6\%). We report all costs as shares of cache-write spend so findings depend only on relative price ratios.

\subsection{Attribution of Cache Writes}

\begin{center}
\small
\begin{tabularx}{\textwidth}{Y r}
\toprule
\textbf{Write Category (Full History)} & \textbf{Share of Write Spend} \\
\midrule
\textbf{Warm rewrite within TTL} (prefix was live, but $<50\%$ of prompt read from cache) & \textbf{59\%} \\
\quad $\hookrightarrow$ Interactive root threads & 30\% \\
\quad $\hookrightarrow$ Spawned sub-agents & 29\% \\
\quad $\hookrightarrow$ Context compaction (prompt shrank $>30\%$) & 1\% \\
Incremental turn growth & 14\% \\
Session cold start & 12\% \\
Idle expiry over human wait & 11\% \\
Idle expiry over tool execution & 4\% \\
\bottomrule
\end{tabularx}
\end{center}

\textbf{Finding 1: The dominant cache expense is failing to read warm prefixes (59\%), not idle expiry (15\%).} Contrary to the assumption that cache misses come primarily from users pausing between turns, nearly three-fifths of write spend occurs while the previous call's entry is still warm.

Within the labelled window (27,533 calls), warm rewrites break down into four causes:

\begin{center}
\small
\begin{tabularx}{\textwidth}{l r Y}
\toprule
\textbf{Labelled Cause} & \textbf{Share of All Writes} & \textbf{Mechanism} \\
\midrule
\texttt{lookback} & 27\% & Turn emitted more content blocks than the 20-block lookback window, stranding the prior breakpoint \\
\addlinespace[2pt]
\texttt{invalidated:*} & 11\% & A prefix block mutated mid-thread (primarily the tools array, stored preferences, rules, or memory digest) \\
\addlinespace[2pt]
\texttt{availability} & 8\% & Prompt and parameters were identical, but the request landed on a serving replica without the warm entry or experienced capacity eviction \\
\addlinespace[2pt]
Compaction / \texttt{over\_ttl} / other & 4\% & Context compaction or TTL boundary races \\
\bottomrule
\end{tabularx}
\end{center}

Two of the three main causes (\texttt{lookback} and \texttt{invalidated:*}, totaling 38\% of all writes) are harness-level Frame defects rather than serving-infrastructure misses; the remaining 50\% of writes in the labelled window are expected cold starts and incremental turn growth, and full-history context compaction (0.8\%, rounded to 1\% in the table above) is likewise an expected size reduction rather than an avoidable miss.

\subsection{Non-Textual Cache Keys}

\textbf{Finding 2: Mutating a request parameter invalidates the cache even when prompt bytes are identical.} Prior to November 9, 2026, 59--96\% of sub-agents each week read less than half of their first call's prompt on call 2 (peaking at 96\% in the week of November 2). Root-cause analysis showed that the turn loop lowered the \texttt{effort} parameter from \texttt{xhigh} on call 1 to \texttt{medium} on call 2. Across the production log, 720 of 720 sub-agents that lowered effort missed the message cache on call 2, whereas 14 of 14 that held effort constant hit it. Controlled traces on an isolated harness confirmed the mechanism (7 of 9 misses before holding effort constant vs.\ 0 of 6 after). Pinning effort across a sub-agent's lifetime reduced the weekly call-2 miss rate from 96\% to 16\% and then 1\%.

\subsection{Prefix Instability vs.\ History Length}

\textbf{Finding 3: Where a mutation lands matters more than its size.} In one traced session, a 1,513-byte update to the MCP-servers block (the 15th of 17 system blocks) invalidated 262k tokens of downstream conversation history. Adding cache breakpoints cannot prevent this loss because every token after the mutated offset changes its prefix hash. Only relocating mutable state below the conversation history---into the uncached tail---eliminates the rewrite.

\subsection{Cold-Start Costs Across Callers}

In a representative week, cold starts accounted for 29\% of all cache-write spend, led by unattended scheduled jobs (which generated 90\% of sub-agent first-call write spend). Scheduled jobs recurred every $\sim$11 minutes (934 of 935 intervals fell between 5 and 60 minutes)---missing the 5-minute TTL---and used per-run session IDs for replica affinity, so only 8 of 1,419 runs read a prior run's prefix.

Conversely, forcing spawned task sub-agents to inherit their parent thread's cached prefix loses money: task sub-agents run a median of 20 calls and would carry the parent's $\sim$253k-token history instead of their own $\sim$22k-token prompt, increasing weekly write spend by 16\% in replay.

\section{System Interventions and Negative Results}

\subsection{Five Prefix-Stability Interventions}

Guided by \S 4, we implemented five harness changes and evaluated each by trace replay before deployment:

\begin{center}
\small
\begin{tabularx}{\textwidth}{L{3.1cm} Y L{2.7cm} L{3.6cm}}
\toprule
\textbf{Intervention} & \textbf{Mechanism} & \textbf{Net Replay Savings (\% Weekly Writes)} & \textbf{Trade-off} \\
\midrule
\textbf{Fixed tools declaration} & Freeze the tool array mid-thread; declare 40 on-demand tools with \texttt{defer\_loading} (93 tokens vs.\ 18,039 full declarations) & $\sim 11\%$ & One extra model turn when an on-demand tool is first requested \\
\addlinespace[3pt]
\textbf{24-hour preference freeze} & Deliver mid-thread preference edits as tail notes instead of mutating the system block & $\sim 2.4\%$ & Edits appear at the end of the prompt rather than in the system header \\
\addlinespace[3pt]
\textbf{24-hour memory-digest freeze} & Hold the summary table of contents constant for 24 hours (eliminating all 10 mid-thread re-renders in the test week) & $\sim 1.3\%$ & Digest item counts can lag by up to 24 hours \\
\addlinespace[3pt]
\textbf{Shared scheduled-job prefix} & Steer recurring jobs via a shared prefix-affinity hint and upgrade to the 1-hour TTL when seen within the hour (raising warm starts from 8 to 1,043 of 1,419 runs) & $\sim 9\%$ (net of $2\times$ write fee) & Runs that do not recur within 1 hour pay the $2.0\times$ write premium \\
\addlinespace[3pt]
\textbf{Disable keep-alive pings} & Turn off background idle pings (\S 5.2) & Eliminates a $6.5\times$ net loss & Idle pauses $>5$ minutes incur a cold rewrite \\
\bottomrule
\end{tabularx}
\end{center}

Combined, the five interventions reduce weekly cache-write spend by \textbf{$\sim$23\%} in replay.

\subsection{Negative Results: Keep-Alive Pings and Long Interactive TTLs}

Replay evaluation also rejected two policies that appear beneficial on intuition alone:

\begin{itemize}
  \item \textbf{Keep-alive pings lose $6.5\times$ what they save.} A background pinger sent 1,901 keep-alive requests over 14 days to prevent 5-minute idle expiries, spending $6.5\times$ more on ping tokens than the rewrites it prevented. Because a keep-alive must fire at $\sim$240 seconds on \emph{every} pause that might exceed 300 seconds---and 970 of 1,107 long tool waits finished between 240 and 300 seconds anyway---most pings are wasted. Even an oracle with perfect foresight of pause durations would save only 5\% of historical spend.
  \item \textbf{A 1-hour TTL on interactive threads increases write spend by 31\%.} While 15\% of weekly root-thread write spend came from users returning after 5--60 minutes, upgrading interactive threads to the 1-hour TTL raises their write multiplier from $1.25\times$ to $2.0\times$ on every turn inside fast tool loops. Across 134 replayed root threads, a 1-hour TTL from turn 1 increases weekly write spend by 31\%; switching to 1-hour after the first expiry increases it by 20\%; even per-thread hindsight optimal selection saves less than 1\%. At $2.0\times$ write cost vs.\ $1.25\times$, a written token must be re-read after a 5--60 minute pause at least 0.65 times to break even; interactive threads average 0.20. Live probes also confirmed that sending a \texttt{1h} marker on a warm \texttt{5m} entry reads the entry without extending its TTL.
\end{itemize}

These negative results motivate a core Frame design rule: \textbf{do not expose raw TTL sliders or keep-alive toggles without replay evaluation.}

\section{Observability and Evaluation Surfaces}

To make Frames actionable to users rather than hidden in harness code, we shipped two monitoring views and designed a pre-deployment gate:

\begin{itemize}
  \item \textbf{The Cache Bill.} Instead of leading with cache hit rate, the \texttt{/frames} Bill headlines \emph{avoidable rewrite share} alongside total read and write shares, grouped by Frame identifier (\texttt{<name>@v<version>-<hash>}) and caller category. On a 7-day production slice (91.5\% token hit rate), the Bill identified 37\% of cache-write spend as avoidable rewrites.
  \item \textbf{The Thread X-Ray.} Selecting any session displays its most recent 40 calls as stacked read/write bars with reset markers and ranks the session's costliest resets. On the session used to build the page, the X-Ray isolated a 308k-token cold start, a 276k-token tool-list mutation, a 262k-token system-block mutation (\S 4.4), and two context compactions (205k and 188k tokens), while showing that the system-block mutation accounted for only 0.3\% of weekly write spend across the workspace and did not warrant a dedicated fix.
  \item \textbf{Policy Replay and Quality Gate (design).} Editing a \texttt{FRAME.md} marks the new version \emph{unevaluated}. Shipping requires (1) a cost replay over recorded project sessions confirming lower projected spend and (2) an automated quality replay using the harness's LLM-as-a-judge rubric whenever prompt ordering or pinned content changes.
\end{itemize}

\section{Empirical Evaluation of Project Frames}

Following the ablation methodology of Generative Agents and Voyager, we evaluate \texttt{FRAME.md} on live model calls by holding the agent, model, user profile, 220-skill catalogue ($\sim$59k-token base system prompt), and project constant, varying only whether the project directory contains the \texttt{FRAME.md} shown in Listing~1 (\S 3.2).

\subsection{Experimental Setup}

We launched 12 new root threads in a single engineering project in the first author's own workspace (containing no other user's data) over 10.4 minutes (roughly 1 minute apart), alternating between \textbf{Frame off} (odd threads, no \texttt{FRAME.md}) and \textbf{Frame on} (even threads, \texttt{FRAME.md} active). Each thread issued a single engineering question requiring no tool calls, isolating the first-call cold/warm behavior of a new thread. Costs are evaluated at standard provider ratios: $1\times$ base input, $0.05\times$ cache read ($0.10\times$ in the base-token-unit tables of \S 7.3--\S 7.4; at $0.10\times$, the 6-thread first-call cost reduction below is 58\% vs.\ 61\% at $0.05\times$), and $1.25\times$ 5-minute cache write.

\subsection{Results}

\textbf{Finding 4: A project Frame converts new threads' opening calls from cache writes into cache reads, raising first-call cache reads from 16.3\% to 72.9\% and reducing first-call input cost by 61\%.}

\begin{center}
\small
\begin{tabular}{l r r}
\toprule
\textbf{Metric (6 New Threads per Arm)} & \textbf{Frame Off} & \textbf{Frame On} \\
\midrule
Uncached input tokens & 2,420 & 3,910 \\
Tokens read from cache & 58,127 & 283,020 \\
Tokens written to cache & 295,691 & 101,390 \\
Mean prompt tokens per thread & 59,373 & 64,720 \\
\textbf{Share of prompt read from cache} & \textbf{16.3\%} & \textbf{72.9\%} \\
\textbf{Relative first-call input cost} & \textbf{1.00$\times$} & \textbf{0.39$\times$ ($-61\%$)} \\
\bottomrule
\end{tabular}
\end{center}

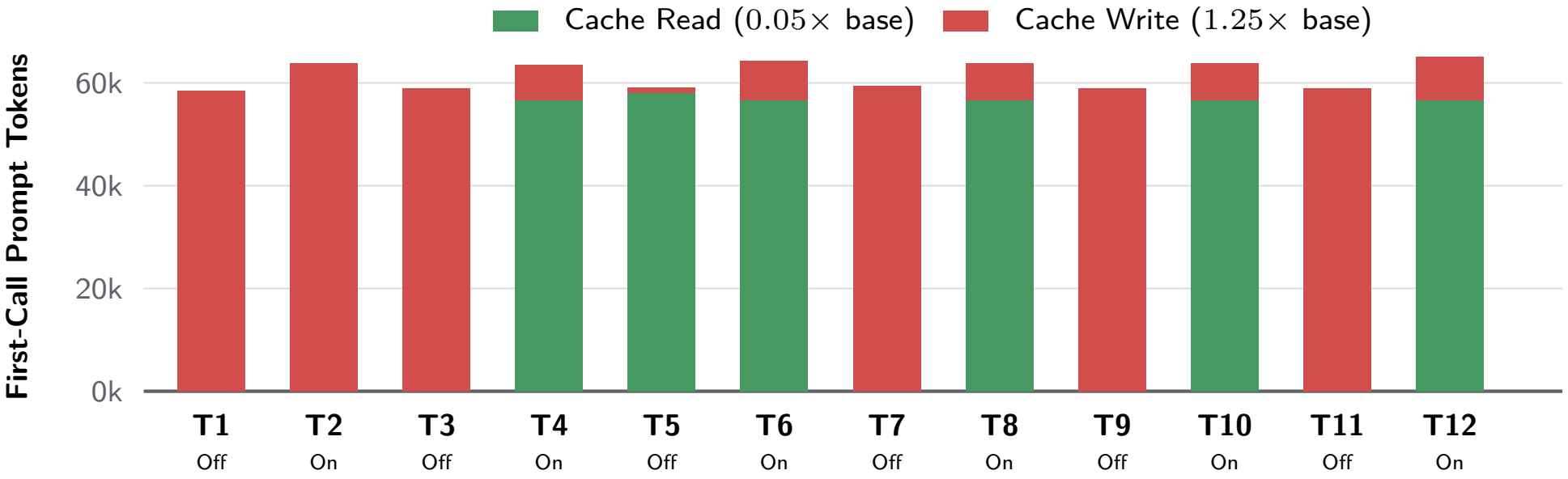
\begin{figure}[htbp]
\centering
\begin{tikzpicture}[font=\sffamily\scriptsize, x=0.92cm, y=0.042cm]
  \foreach \y/\lbl in {0/0k, 20/20k, 40/40k, 60/60k} {
    \draw[gray!25] (0.4,\y) -- (13.0,\y);
    \node[left, text=tailgray] at (0.35,\y) {\lbl};
  }
  \draw[thick, tailgray] (0.4,0) -- (13.0,0);
  \node[rotate=90, above, font=\sffamily\scriptsize\bfseries] at (-0.45,32) {First-Call Prompt Tokens};

  \fill[writecrimson!80] (0.7,0) rectangle (1.3,58.5);
  \fill[writecrimson!80] (1.7,0) rectangle (2.3,63.9);
  \fill[writecrimson!80] (2.7,0) rectangle (3.3,58.9);
  \fill[readgreen!80] (3.7,0) rectangle (4.3,56.6);
  \fill[writecrimson!80] (3.7,56.6) rectangle (4.3,63.5);
  \fill[readgreen!80] (4.7,0) rectangle (5.3,58.1);
  \fill[writecrimson!80] (4.7,58.1) rectangle (5.3,59.2);
  \fill[readgreen!80] (5.7,0) rectangle (6.3,56.6);
  \fill[writecrimson!80] (5.7,56.6) rectangle (6.3,64.3);
  \fill[writecrimson!80] (6.7,0) rectangle (7.3,59.4);
  \fill[readgreen!80] (7.7,0) rectangle (8.3,56.6);
  \fill[writecrimson!80] (7.7,56.6) rectangle (8.3,63.8);
  \fill[writecrimson!80] (8.7,0) rectangle (9.3,58.9);
  \fill[readgreen!80] (9.7,0) rectangle (10.3,56.6);
  \fill[writecrimson!80] (9.7,56.6) rectangle (10.3,63.8);
  \fill[writecrimson!80] (10.7,0) rectangle (11.3,58.9);
  \fill[readgreen!80] (11.7,0) rectangle (12.3,56.6);
  \fill[writecrimson!80] (11.7,56.6) rectangle (12.3,65.0);

  \foreach \t/\arm in {1/Off, 2/On, 3/Off, 4/On, 5/Off, 6/On, 7/Off, 8/On, 9/Off, 10/On, 11/Off, 12/On} {
    \node[below, align=center] at (\t, -1.5) {\textbf{T\t}\\{\tiny \arm}};
  }

  \fill[readgreen!80] (3.5,70) rectangle (3.9,74);
  \node[right] at (4.0,72) {Cache Read ($0.05\times$ base)};
  \fill[writecrimson!80] (7.5,70) rectangle (7.9,74);
  \node[right] at (8.0,72) {Cache Write ($1.25\times$ base)};
\end{tikzpicture}
\caption{First-call cache read vs.\ write tokens across the 12 alternating root threads in Table~\ref{tab:threads12}. Once Thread 2 compiles and writes the 56,604-token project Frame, every subsequent \textbf{Frame On} thread (T4, T6, T8, T10, T12) reads all 56,604 Frame tokens from cache.}
\label{fig:ab-eval}
\end{figure}

Table~1 and Figure~\ref{fig:ab-eval} break down each thread in launch order:

\begin{table}[htbp]
\centering
\caption{Per-thread first-call cache behavior across 12 alternating root threads (\S 7.2).}
\label{tab:threads12}
\small
\begin{tabular}{r l r r r}
\toprule
\textbf{Thread} & \textbf{Arm} & \textbf{Cache Read (tokens)} & \textbf{Cache Write (tokens)} & \textbf{Relative Cost (vs.\ Thread 1)} \\
\midrule
1 & Off & 0 & 58,535 & $1.00\times$ \\
2 & On & 0 & 63,860 & $1.09\times$ \\
3 & Off & 0 & 58,889 & $1.01\times$ \\
4 & On & 56,604 & 6,886 & $0.18\times$ \\
5 & Off & 58,127 & 1,067 & $0.06\times$ \\
6 & On & 56,604 & 7,744 & $0.18\times$ \\
7 & Off & 0 & 59,441 & $1.02\times$ \\
8 & On & 56,604 & 7,246 & $0.17\times$ \\
9 & Off & 0 & 58,881 & $1.01\times$ \\
10 & On & 56,604 & 7,240 & $0.17\times$ \\
11 & Off & 0 & 58,878 & $1.01\times$ \\
12 & On & 56,604 & 8,414 & $0.19\times$ \\
\bottomrule
\end{tabular}
\end{table}

Three behaviors stand out:
\begin{enumerate}
  \item \textbf{Write once, read five times:} Thread 2 writes the 56,604-token compiled Frame (\texttt{agent-harness-eng@\allowbreak v1-aacd33e5a458}) plus its thread-specific tail. Threads 4, 6, 8, 10, and 12 each read all 56,604 Frame tokens from cache and write only 6,886--8,414 thread-local tokens.
  \item \textbf{Unframed sharing is routing luck:} Five of six unframed threads write their entire $\sim$59k-token prefix from scratch because each uses its own session ID for replica affinity. Thread 5 hits Thread 3's cache only because random load balancing landed on the same replica---mirroring the 8-in-136 baseline warm-start rate (\S 4.5).
  \item \textbf{Break-even on the second thread:} Pinning 3 project files enlarges the framed prompt by $\sim$5.3k tokens (+9\% cold write cost on Thread 2), but each subsequent warm thread costs $\sim$82\% less than a cold unframed thread, recovering the cold-start premium tenfold on the very first reuse.
\end{enumerate}

\subsection{Lifetime Evaluation: When \texttt{lifetime:\ auto} Pays}

To test arrivals spaced beyond the 5-minute TTL, we ran 10 new multi-call root threads (each reading a repository file and counting its lines across 2--4 model calls) spaced 7.1--15.0 minutes apart across three arms: \textbf{No Frame}, \textbf{Frame (\texttt{5m})}, and \textbf{Frame (\texttt{auto})}. Because every inter-thread gap exceeded 5 minutes, all 5-minute cache entries expired between threads. Costs are expressed in base-input-token equivalents ($1\times$ base input, $0.10\times$ cache read, $1.25\times$ 5-minute write, $2.0\times$ 1-hour write):

\begin{center}
\small
\begin{tabularx}{\textwidth}{Y r r r}
\toprule
\textbf{Mean per Thread} & \textbf{No Frame ($n=3$)} & \textbf{Frame, \texttt{5m} ($n=3$)} & \textbf{Frame, \texttt{auto} ($n=4$)} \\
\midrule
First-call tokens read from cache & 0 & 0 & 28,302 \\
First-call tokens written (of which 1h) & 59,975 (0) & 64,831 (0) & 36,536 (14,151) \\
First-call share of prompt read from cache & 0.0\% & 0.0\% & 43.0\% \\
First-call cost (base-token units) & 75,615 & 82,239 & 60,083 ($-27\%$ vs.\ \texttt{5m}) \\
Whole-turn cost (base-token units) & 96,245 & 105,795 & 80,962 ($-23\%$ vs.\ \texttt{5m}) \\
\bottomrule
\end{tabularx}
\end{center}

In the \texttt{auto} arm, Thread 1 starts cold and writes a 5-minute entry (81,442 units). Thread 2 arrives 12.6 minutes later; seeing a prior call within the hour, \texttt{auto} promotes the 56,604-token Frame to the 1-hour cache at the $2.0\times$ write rate (124,676 units, +25\% cumulative vs.\ \texttt{5m}). Threads 3 and 4 (arriving 7.4 and 15.0 minutes later) each read all 56,604 Frame tokens from the 1-hour cache (17,115 and 17,099 units), bringing cumulative first-call cost 10\% below \texttt{5m} on Thread 3 and \textbf{27\% below \texttt{5m} on Thread 4}. Conversely, when threads arrive more than 5 minutes apart, a fixed \texttt{5m} Frame costs \textbf{8.8\% more} than no Frame at all because its pinned files enlarge every cold write without ever being shared. Two implementation details govern this path: (1) the ``served within the past hour'' tracker is process-local, so restarting the harness resets \texttt{auto} warmth back to a 5-minute cold cycle; and (2) subsequent calls inside Thread 1 also emit the 1-hour marker once the tracker records call 1, which reads Thread 1's warm 5-minute entry without extending its TTL (\S 5.2).

\subsection{Pinned Files: Eliminating Opening Read Turns}

To measure whether pinning frequently read files offsets their token overhead, we ran 12 new threads (alternating 45 seconds apart so both arms stayed warm) comparing a \texttt{5m} Frame \textbf{without pins} (51,642 Frame tokens) against the same Frame \textbf{with 3 pinned files} (56,604 Frame tokens; +4,962 tokens). Each thread asked a question answered by one of the three files and instructed the agent to read the file from disk only if the answer was not already in context:

\begin{center}
\small
\begin{tabular}{l r r}
\toprule
\textbf{Mean per Warm Thread (5 Threads per Arm)} & \textbf{Frame Without Pins} & \textbf{Frame With 3 Pins} \\
\midrule
Model calls per turn & 2.0 & 1.0 \\
Threads issuing a file-read tool call & 5 of 5 & 0 of 5 \\
Frame tokens read on call 1 & 51,642 & 56,604 \\
Whole-turn cost (base-token units) & 28,185 & 16,936 ($-40\%$) \\
Turn wall-clock latency & 17.8 s & 12.6 s ($-29\%$) \\
\bottomrule
\end{tabular}
\end{center}

When a thread needs a pinned file, having it resident in the Frame eliminates the tool call and the second model turn altogether, cutting whole-turn cost by \textbf{40\%} and latency by \textbf{29\%} with identical answer content. Because 4,962 pinned tokens cost $\sim$496 base-token units per warm call versus $\sim$11,300 units for an extra file-read turn, a pinned file breaks even whenever threads read it at least once every \textbf{$\sim$23 warm calls}.

\section{Frame Scopes Beyond the Project}

A project is only one way to group calls that share a prefix. To determine where broader Frame selectors would pay off, we categorized all 3,521 session-opening calls from November 9--23, 2026 by caller type:

\begin{center}
\small
\begin{tabularx}{\textwidth}{Y r r r}
\toprule
\textbf{Caller Category} & \textbf{Opening Calls} & \textbf{Share Read from Cache} & \textbf{Share of Opening-Call Writes} \\
\midrule
Scheduled-job runs & 2,763 & 4.1\% & 74.3\% \\
Interactive root threads & 247 & 0.0\% & 12.1\% \\
Role sub-agents (\texttt{critic}, \texttt{fixer}, \texttt{scout}, etc.) & 429 & 9.1\% & 8.3\% \\
Ad-hoc sub-agents & 66 & 0.6\% & 3.7\% \\
Forked threads & 16 & 15.4\% & 1.5\% \\
\bottomrule
\end{tabularx}
\end{center}

Every caller category starts predominantly cold. While only the project scope is implemented today (\S 7), the distribution above motivates six additional scopes:

\begin{enumerate}
  \item \textbf{Job Frame (\texttt{scope:\ job:<id>}):} Pins a recurring job's instruction, recurring input files, and toolset ahead of per-run state. Across 2,724 same-job intervals, 0 recurred within 5 minutes but 2,273 (83\%) recurred within 1 hour (median 30 minutes)---the exact regime where \texttt{lifetime:\ auto} upgrades to the 1-hour cache. Because 5 jobs generate 78\% of all scheduled runs, five \texttt{FRAME.md} files cover most of the volume.
  \item \textbf{Fleet Frame with Schedule Alignment (\texttt{scope:\ fleet}):} Across all 39 scheduled jobs, 726 of 2,762 consecutive runs already land within 5 minutes of another job. Placing shared base instructions, rules, and tools in an outer Fleet Frame---and allowing the scheduler to nudge jobs within their jitter tolerance into shared 5-minute windows---lets disparate jobs read one shared 5-minute entry without paying the $2.0\times$ 1-hour write fee. Whereas keep-alive pings failed by paying to hold the cache until a caller arrived (\S 5.2), schedule alignment moves the caller to when the cache is warm.
  \item \textbf{Role Frame (\texttt{scope:\ role:<name>}):} Sub-agent specialists (\texttt{critic}, \texttt{fixer}, \texttt{scout}) use a fixed charter and tool scope regardless of which parent thread spawned them. Currently, sharing stops at the parent: 385 of 429 role starts read $<50\%$ from cache, yet 97 of those 385 launched within an hour of another parent running the identical role, charter version, and model. Deriving replica affinity from \texttt{(role, charter\_hash, model)} under \texttt{lifetime:\ auto} converts those cross-parent starts into cache reads.
  \item \textbf{Fork Frame (\texttt{scope:\ fork}):} A forked thread inherits its parent's conversation history up to the branch point (median opening prompt: 99k tokens). Eight of 16 forks launched within 66 seconds of the parent's last call while the parent's cache was warm; 3 read 62k--100k tokens, proving prefix compatibility, while 5 missed and rewrote 82k--98k tokens due to session-scoped replica affinity. A Fork Frame steers the fork's opening call using the parent's affinity hint before switching to its own hint as the histories diverge.
  \item \textbf{Briefing Frame (\texttt{scope:\ briefing}):} When a coordinator fans out multiple sub-agents over the same large artifact (a diff, log, or design doc), inlining the artifact inside each worker's custom instruction breaks prefix sharing across siblings. A Briefing Frame places shared task artifacts before the per-worker instruction for the duration of the fan-out.
  \item \textbf{Purpose Frame (\texttt{scope:\ purpose:<tag>}):} Threads dedicated to a recurring workflow outside a single project---such as code review, incident triage, or evaluation judging---can select a Frame by workflow tag, pinning the rubric or runbook once across a batch of evaluations.
\end{enumerate}

\textbf{Composition and Precedence.} Frames stack at most two levels deep (an outer Fleet or Team base Frame plus an inner Job, Role, or Project Frame) so they consume at most 2 of the provider's 4 cache breakpoints, leaving 2 breakpoints for conversation history. When multiple scopes match a call, the most specific wins: $\texttt{fork} > \texttt{role / job} > \texttt{purpose} > \texttt{project}$.

\section{Limitations}

\begin{itemize}
  \item \textbf{Single-workspace observational study:} The production trace comes from one power user's workspace with heavy scheduled-job and sub-agent traffic. While the diagnostic taxonomy and Frame mechanics generalize, exact write-spend shares will vary with workload mix.
  \item \textbf{Controlled live evaluation scale:} The three live experiments (\S 7) total 34 threads on a single project and model; longitudinal evaluation across diverse tasks and automated judge scoring on open-ended multi-step edits remain future work.
  \item \textbf{Replay vs.\ live intervention savings:} The 23\% weekly savings in \S 5.1 are trace-replay estimates; longitudinal live verification across a full release cycle remains future work.
  \item \textbf{Provider and rate-ratio assumptions:} Cost shares assume a single model's relative rate ratios ($1\times$ / $0.05$--$0.10\times$ / $1.25\times$ / $2.0\times$) because historical rows did not log the model per call, and our empirical study targets an explicit prefix-breakpoint API rather than a storage-billed \texttt{CachedContent} or self-hosted vLLM prefix caches.
  \item \textbf{Cross-user privacy side channels:} Sharing a Team Frame across multiple users introduces a cache-timing side channel (a fast cache hit can reveal whether guessed text sits in a colleague's prefix) and requires access-control verification before deployment.
\end{itemize}

\section{Related Work}

\begin{itemize}
  \item \textbf{Agent Memory:} Generative Agents (Park et al., 2023) introduced reflective memory streams; MemGPT (Packer et al., 2023) introduced OS-inspired virtual context paging; CoALA (Sumers et al., 2023) formalized episodic, semantic, and procedural memory. Frames extend the OS hierarchy one layer lower, from RAM paging to CPU cache residency.
  \item \textbf{Agent Skills and Tools:} Toolformer (Schick et al., 2023) trained models to invoke APIs; Voyager (Wang et al., 2023) built an ever-growing skill library; Anthropic's Agent Skills (2025) standardized skills as progressively disclosed \texttt{SKILL.md} files, inspiring \texttt{FRAME.md}.
  \item \textbf{Prompt and KV Caching:} Serving systems such as vLLM automatic prefix caching (Kwon et al., 2023) and LMCache optimize engine-level KV reuse, while provider APIs expose billing primitives. Frames operate one layer above the serving engine: they govern how the agent orders, freezes, routes, and evaluates its prompt bytes so engine-level caches actually hit.
\end{itemize}

\section{Conclusion}

Memory and Skills govern what an agent's prompt says; Frames govern what it costs to keep saying it. In a production agent with an 89.9\% cache hit rate, cache writes still consumed 54--68\% of input spend, and 59\% of that write spend came from warm prefixes the agent itself invalidated or failed to route to. Treating the prompt prefix as a named, versioned, replay-evaluated object yielded five harness fixes worth 23\% of weekly write spend, ruled out two money-losing heuristics, and---when compiled from a declarative \texttt{FRAME.md} file---raised first-call cache reads on new project threads from 16.3\% to 72.9\%, cutting opening-call input cost by 61\%.

\section*{Acknowledgements}

We thank Cody Kwok for his feedback on drafts of this paper.

\section*{References}

\begin{enumerate}[label={[\arabic*]},leftmargin=2.0em,itemsep=3pt]
  \item Anthropic. 2025a. Equipping agents for the real world with Agent Skills. \url{https://www.anthropic.com/engineering/equipping-agents-for-the-real-world-with-agent-skills}
  \item Anthropic. 2025b. Prompt caching. Claude API documentation.
  \item Kwon, W., Li, Z., Zhuang, S., Sheng, Y., Zheng, L., Yu, C.\ H., Gonzalez, J.\ E., Zhang, H., and Stoica, I. 2023. Efficient Memory Management for Large Language Model Serving with PagedAttention. \emph{SOSP 2023}. arXiv:2309.06180.
  \item Packer, C., Wooders, S., Lin, K., Fang, V., Patil, S.\ G., Stoica, I., and Gonzalez, J.\ E. 2023. MemGPT: Towards LLMs as Operating Systems. arXiv:2310.08560.
  \item Park, J.\ S., O'Brien, J.\ C., Cai, C.\ J., Morris, M.\ R., Liang, P., and Bernstein, M.\ S. 2023. Generative Agents: Interactive Simulacra of Human Behavior. \emph{UIST 2023}. arXiv:2304.03442.
  \item Schick, T., Dwivedi-Yu, J., Dess\`{i}, R., Raileanu, R., Lomeli, M., Zettlemoyer, L., Cancedda, N., and Scialom, T. 2023. Toolformer: Language Models Can Teach Themselves to Use Tools. \emph{NeurIPS 2023}. arXiv:2302.04761.
  \item Sumers, T.\ R., Yao, S., Narasimhan, K., and Griffiths, T.\ L. 2023. Cognitive Architectures for Language Agents. \emph{TMLR 2024}. arXiv:2309.02427.
  \item Wang, G., Xie, Y., Jiang, Y., Mandlekar, A., Xiao, C., Zhu, Y., Fan, L., and Anandkumar, A. 2023. Voyager: An Open-Ended Embodied Agent with Large Language Models. arXiv:2305.16291.
\end{enumerate}

\end{document}